\documentclass{article}

 \usepackage[preprint]{neurips_2026}

\usepackage[utf8]{inputenc} 
\usepackage[T1]{fontenc}    
\usepackage{hyperref}       
\usepackage{url}            
\usepackage{booktabs}       
\usepackage{amsmath}
\usepackage{amsfonts}       
\usepackage{nicefrac}       
\usepackage{microtype}      
\usepackage{xcolor}         
\usepackage{enumitem}
\usepackage{graphicx}

\usepackage{tikz}
\usetikzlibrary{arrows.meta,positioning}

\usepackage{listings}
\title{Learning What to Improve:\\Group-Level Gap Detection for Self-Evolving Agents}

\author{%
  Florin Cuconasu\textsuperscript{1}\thanks{Work done during an internship at Microsoft.}
  \quad
  Kwei-Herng Lai\textsuperscript{2}
  \quad
  Mohammad Alqudah\textsuperscript{2} \\
  \textsuperscript{1}Sapienza University of Rome \quad
  \textsuperscript{2}Microsoft \\
  \texttt{cuconasu@diag.uniroma1.it}
}

\begin{document}

\maketitle

\begin{abstract}
Self-evolving agents update themselves from experience, but doing so presupposes a signal (e.g., a reward, test, or evaluator) that already states what the agent should improve. This
signal is harder to obtain when an agent serves a \emph{group} rather than a single
user: evidence for a shortfall is often distributed across several people and
conversations, so no single turn or complaint reveals it in full. We study the
resulting problem of discovering this target from a group's activity itself, which we
call \emph{group-level gap detection}. We address it by learning a \emph{gap
definition}, a readable, revisable criterion for what counts as an agent-addressable
shortfall, directly from group activity: an insight extractor and refiner revise the
definition from conversations and any available feedback, under an update policy that
decides when a revision is proposed and whether it is adopted. We evaluate the
framework on a controlled synthetic corpus with gold-labeled gaps and on real
production conversations with only weak supervision. Across four detector models,
learning the definition increases mean recall by 14.8\% on synthetic data and by
38.2\% on production data. These results suggest that learning what counts as a gap
makes unmet group needs substantially easier to detect.
\end{abstract}

\section{Introduction}
\label{sec:intro}

Self-evolving agents improve their prompts, tools, memories, skills, or code from
experience. Building such an agent requires answering three questions: \emph{what}
should change, \emph{when} should the change happen, and \emph{how} should the agent make
it? Recent systems provide increasingly strong answers to the last question through
prompt optimization, tool creation, and code or architecture search
\citep{hu2024automated,agrawal2026gepa,novikov2025alphaevolve,
zhang2025darwin,gao2025survey}. Yet these methods usually assume that a reward, test, or
evaluator already states what success means. This assumption is harder to satisfy when
an agent serves a \emph{group} rather than a single user: a group's needs emerge from
the coordination and knowledge of several people (e.g., a chat channel, a shared workspace) \citep{wegner1987transactive,
malone1994interdisciplinary}, so no single
request, correction, or complaint need state what is missing. We study the earlier
problem of discovering \emph{what needs improvement} from a group's activity itself. We
call this problem \textbf{group-level gap detection}: finding observable shortfalls in a
group's workflow that an agent-side change could improve. Gap detection sits within a
broader shift toward meta-agents, systems that build, optimize, or supervise other
agents, but here the signal such a system would act on must first be discovered rather
than given.


Groups make this problem concrete in ways a single-user evaluator cannot capture.
Consider an agent that routes a bug to the wrong owner: one teammate corrects it,
another encounters the same error a week later, and a third quietly completes the task
by hand. No single turn contains the whole failure. A task-level evaluator scores each
exchange separately and misses the recurring pattern; addressee recognition only
identifies who is being addressed \citep{inoue2025llm}; and a sentiment monitor may miss
the failure entirely, or mistake frustration with the product for frustration with the
agent. Existing single-turn rewards and complaints therefore provide an incomplete
target for self-evolution in a group.


Some group needs are visible only as patterns: several people may repeatedly ask for
the same status update, even if the agent answers every request correctly, or
preferences may conflict, as when one member wants reminders for every open task while
the rest of the group wants them only when work is blocked. These signals rarely come
with clean labels: people correct an answer, repeat work, or stop using the agent
instead of filing a failure report. Detecting gaps therefore requires connecting
evidence over time, separating individual requests from shared needs, and adapting to
each group's norms.


We address these challenges with a structured, readable \emph{gap definition} that tells
a detector which agent-addressable shortfalls to report. Unlike a static definition, this
criterion is \emph{learned over time} from the group's activity. A persistent gap memory connects
evidence across interactions; an insight extractor identifies patterns and blind spots in
the current definition; and a refiner periodically produces a revised version. The system
changes an explicit decision rule rather than model weights, so every definition and
revision remains available for inspection.

We evaluate the framework using both controlled and real group activity. We screened
$1{,}028$ internal channel threads and retained $183$ in which a person explicitly invoked
an agent, covering $11{,}425$ messages and $2{,}158$ invocations. We also generated 103
multi-party conversations containing 3,082 messages and 187 annotated gaps. 
Across four detector models and three runs, learning raises mean recall on synthetic data
from 55.3 with the static definition to 63.5 (+14.8\%). More importantly, on production
data, it raises mean recall from 46.1 to 63.7 (+38.2\%).

Our contributions are:
\begin{itemize}[leftmargin=*,nosep]
  \item a formulation of group-level gap detection as the problem of deciding what a
  self-evolving agent should improve in a multi-user environment;
  \item a framework that learns and revises a group-specific gap definition
  over time; and
  \item an evaluation on a controlled synthetic corpus and held-out production data across four detector models.
\end{itemize}

\section{Related Work}
\label{sec:related}
Self-evolving agents adapt their code, tools, or architecture through search over an
evaluated population \citep{hu2024automated, novikov2025alphaevolve, zhang2025darwin,
gao2025survey}, while reflective optimizers such as GEPA \citep{agrawal2026gepa}, OPRO
\citep{yang2024opro}, and Reflexion \citep{shinn2023reflexion} revise prompts or
behavior using natural-language feedback on past attempts; both start from a given
target, a task paired with a score, test, or reference feedback, and study the
procedure that acts on it.
Other work studies agents in multi-party settings: when to speak in group chat
\citep{houde2025controlling}, how reliability degrades over multi-turn conversation
\citep{laban2026lost}, and who a message is addressed to \citep{inoue2025llm}.
Coordination theory \citep{wegner1987transactive, malone1994interdisciplinary} shows
that knowledge and responsibility are distributed across members, so an unmet need may
not surface in any single message or participant.
We differ from both lines along the same axis: rather than optimizing against a known
target or characterizing multi-party interaction directly, we study how that target, a
gap definition, can itself be inferred and revised from a group's activity over time,
prior to and in support of the methods above.

\section{Framework}
\label{sec:method}

A group-level gap cannot be defined by negative sentiment or an incorrect answer alone. 
The same agent behavior can be acceptable for one group and disruptive for another, and supporting
evidence is often split across people and conversations. We represent the group's
criterion for what counts as a gap as a natural-language \emph{gap definition} $\theta$,
which may change over time as the framework learns from group activity. The definition contains
a decision rule, a small set of properties with allowed values, and positive and negative
examples, and states what evidence is needed and when a problem is substantial enough to
report. We keep it as readable text so people can inspect what the system treats as a gap,
compare versions, and correct a rule that does not reflect their needs.

The framework observes a group's activity as a stream $x_1, x_2, \ldots$ of multi-turn
interactions arriving in temporal order, where each $x_t$ may be an entire conversation,
part of one, or a single thread, depending on how a deployment segments the group's
activity. A detector $D$ reads each interaction under the current definition and
maintains a persistent \emph{gap memory} $M$. It stores every gap found so far, together
with its supporting evidence, a status (open, mitigated, or dismissed), and a compact
record of chat state, such as who raised each gap and who interacts with the agent most,
so that a pattern distributed across participants, not only across time, remains
visible to the detector. The memory is updated as new evidence arrives across later
interactions, so a single gap can be revisited and refined well after it is first
opened. At step $t$, the detector applies the current
definition to the new interaction and the memory inherited from earlier steps:
\begin{equation}
  (\widehat G_t, M_t) = D(x_t, M_{t-1}; \theta),
  \label{eq:detector}
\end{equation}
where $\widehat G_t$ is the set of gaps reported at step $t$, that is, the newly opened gaps together
with updates to gaps already in $M_{t-1}$, and $M_t$ is the resulting memory. 
Because $M_t$ persists across steps, $\widehat G_t$ can reflect evidence accumulated over several interactions rather than only what is visible in $x_t$ alone.
The definition $\theta$ is fixed within Eq.~\ref{eq:detector}: it is
revised only at the points described below, not re-estimated at every $t$.

\paragraph{Learning from group activity ($I$, $R$, $U$).}
An \emph{insight extractor} $I$ reads a conversation $x_t$, the current definition
$\theta$, and any feedback $f_t$ available for that conversation (e.g., a correction, a
validation label): $\iota_t = I(x_t, \theta; f_t)$. Rather than detecting gaps directly,
$I$ describes how $\theta$ handled the evidence: which distinctions were useful, which
observed patterns it could not express, and which boundary cases it confused.

A \emph{refiner} $R$ combines the insights collected over a batch of conversations into
one candidate definition, drawing also on a \emph{refiner memory} $H$ that accumulates
rationale about past definitions (what was changed, why a revision was accepted or
discarded, and which edits underperformed): $\theta' = R(\theta, \{\iota_t\}_{t \in B}, H)$.
Consulting $H$ keeps $R$ from re-proposing an unsuccessful change it has already tried. $R$
can edit the properties, their values, and the decision rule. Together, $I$ and $R$ form
the \emph{definer}, whose joint output determines any resulting change to $\theta$. We say
the definer is \emph{triggered} whenever $R$ is invoked over the insights accumulated after
the last revision.

An \emph{update policy} $U$ governs two decisions the deployment setting must specify:
when to trigger the definer (e.g., after every $B$ conversations, or when feedback
becomes available), and whether to accept the candidate $\theta'$ in place of $\theta$.
Where labeled held-out data is available, acceptance can be \emph{gated}: $\theta'$ and
$\theta$ are both scored on this held-out set, and $\theta'$ replaces $\theta$ only if it
does not regress, with rejected candidates and their rationale kept in $H$ so the same
change is not proposed again. Where no such labels exist, acceptance instead relies on
the insights and rationale the definer has already gathered from activity, without a
held-out comparison. Section~\ref{sec:experiments} describes the two instances of $U$
evaluated in this paper, one using each mechanism.


\paragraph{Relation to reflective prompt optimization.}
Updating $\theta$ resembles reflective prompt optimization, but the two problems start
from different assumptions. Prompt optimizers such as GEPA \citep{agrawal2026gepa} assume
a fixed task and a score that says how well each candidate prompt performs. In our
problem, the criterion itself is unknown: the system must infer which recurring behaviors
and unmet needs should count as failures for the group. Reflective prompt optimization
can help revise $\theta$ when suitable reference feedback exists, and we use GEPA as a
baseline in that case; it does not by itself specify how to recover a group-specific
criterion from evidence distributed across people, interactions, and time.

\section{Experiments}
\label{sec:experiments}
\paragraph{Models and data.}
We evaluate four detector models: \texttt{gpt-5.6-sol} (Sol), \texttt{gpt-5.6-luna}
(Luna), \texttt{MAI-Thinking-1} (MAI), and \texttt{DeepSeek-V4-Pro} (DS-Pro). Within a
run, the same model performs detection, insight extraction, and refinement. We use
\texttt{grok-4.3} as the independent judge and \texttt{Kimi-K2.6} to generate the
synthetic conversations.


We instantiate the update policy $U$ (Section~\ref{sec:method}) across two settings:
gated on the synthetic corpus, which provides a labeled validation split, and ungated
on production data, which does not.

The synthetic corpus contains 103 multi-party conversations with 3,082 message-level
turns, in which people interact with a functioning tool-using agent, resulting in 187
gaps. We use 33 conversations (66 gaps) for training, 20 (38 gaps) for the validation
split, and 50 (83 gaps) for testing; related scenarios stay in the same split, and the
partition is fixed in advance. Training uses batches of four conversations, producing
nine candidate definitions per run, each evaluated against the validation split
before acceptance.

The production study uses a real internal support channel: 153 threads for training and
30 temporally later threads for testing, with 17 gold gaps hand-labeled by expert
annotators instructed with the agent's intended behavior. No validation split is used
here, consistent with the ungated mechanism above.

\paragraph{Metrics.}
Gap detection is the screening stage of a larger improvement process: a missed gap
creates no candidate for later stages to inspect, while a false positive remains visible
and can be rejected before the agent is changed. We therefore use the number of gold gaps
recovered (recall) as the primary outcome; precision and F1 are reported in
Appendix~\ref{app:precision-f1}. We repeat the full pipeline three times per model and setting,
and report mean test recall throughout.


\begin{table}[t]
\centering
\small
\begin{tabular}{@{}lccc@{}p{1.2em}@{}cc@{}}
\toprule
& \multicolumn{3}{c}{\textbf{Synthetic test (83 gaps)}} &
& \multicolumn{2}{c}{\textbf{Production test (17 gaps)}} \\
\cmidrule(l){2-4} \cmidrule(lr){6-7}
\textbf{Model} & \textbf{v0} & \textbf{GEPA} & \textbf{Learned}
& & \makebox[4.2em][c]{\textbf{v0}} & \makebox[4.2em][c]{\textbf{Learned}} \\
\midrule
Sol    & 61.4 & 57.8 & \textbf{68.7} & & 52.9 & \textbf{80.4} \\
Luna   & 53.8 & 66.3 & \textbf{66.7} & & 52.9 & \textbf{64.7} \\
MAI    & 27.7 & 33.7 & \textbf{40.2} & & 21.6 & \textbf{41.2} \\
DS-Pro & \textbf{78.3} & 77.1 & \textbf{78.3} & & 56.9 & \textbf{68.6} \\
\midrule
\textit{Mean} & 55.3 & 58.7 & \textbf{63.5} & & 46.1 & \textbf{63.7} \\
\bottomrule
\end{tabular}
\caption{Mean test recall (\%). \textbf{v0} is the initial definition before any
revision; \textbf{Learned} is the definition produced by our framework, which matches or
exceeds v0 for every model in both settings. \textbf{GEPA} is not available for the production
setting since labeled validation data is missing.}
\label{tab:results}
\end{table}

\paragraph{Synthetic conversations.}
Table~\ref{tab:results} reports test recall per
model. The same initial definition (v0) is interpreted very differently across models,
and learning raises mean recall for Sol, Luna, and MAI.
For DS-Pro, the gate rejects every candidate revision under the gated mechanism and therefore retains
v0, which already scores highest among the four models. Averaged across models, learning
raises mean recall by 8.2 points.


\paragraph{Production conversations.}
After adaptation on the 153 production threads, mean recall increases for every model
(Table~\ref{tab:results}), with the largest gains for Sol and MAI, and rises from 46.1
to 63.7 on average (+38.2\%). We do not
include GEPA in the production study because the training threads provide neither the
per-example score nor the error explanation required by our GEPA setup, consistent with
its reliance on the gated mechanism above.

\section{Discussion and Conclusion}
\label{sec:discussion}
We introduced group-level gap detection as a distinct problem from single-user
self-evolution: identifying, from a group's own activity, what an agent-side change
should target before any evaluator or reward can be defined. Our framework learns and
revises a gap definition $\theta$ from evidence accumulated across interactions, keeping
that definition as inspectable text. On both a controlled synthetic corpus and real
production data, learning $\theta$ raises detection recall substantially over an initial
definition.
A natural extension is an \emph{online} setting, where the detector and definer operate directly on a live conversation stream, 
raising the question of \emph{when} to trigger them during ongoing activity rather than at boundaries fixed in advance.
Appendix~\ref{app:architecture} discusses one such trigger, a sentiment monitor over
lightweight signals such as reactions or repeated complaints. Realizing this online
setting, and evaluating how quickly it converges without labeled supervision, is a
direction we leave for future work.




\newpage
\section*{Responsible Use Statement}
\label{sec:responsible-use}

Group-level gap detection reads a group's conversational activity to infer where an
agent falls short, so deployments should treat what evidence is collected and retained
as a first-order design choice. A separate risk is downstream: the learned definition
determines what a self-evolving agent is told to fix, so a definition that drifts or is
gamed can silently steer the agent's behavior without a human necessarily reviewing the
change. Our design mitigates this in part by keeping the definition as readable,
inspectable text rather than opaque weights, and by using a gated update policy that
rejects revisions which regress on held-out evidence; false positives are also
recoverable, since they can be filtered downstream before any agent-side change is made
(Section~\ref{sec:experiments}, Appendix~\ref{app:precision-f1}).

\bibliographystyle{unsrtnat}
\bibliography{biblio}

@inproceedings{
zhang2025darwin,
title={Darwin G\"odel Machine: Open-Ended Evolution of Self-Improving Agents},
author={Jenny Zhang and Shengran Hu and Cong Lu and Robert Tjarko Lange and Jeff Clune},
booktitle={The Fourteenth International Conference on Learning Representations},
year={2026},
url={https://openreview.net/forum?id=pUpzQZTvGY}
}

@misc{novikov2025alphaevolve,
      title={AlphaEvolve: A coding agent for scientific and algorithmic discovery}, 
      author={Alexander Novikov and Ngân Vũ and Marvin Eisenberger and Emilien Dupont and Po-Sen Huang and Adam Zsolt Wagner and Sergey Shirobokov and Borislav Kozlovskii and Francisco J. R. Ruiz and Abbas Mehrabian and M. Pawan Kumar and Abigail See and Swarat Chaudhuri and George Holland and Alex Davies and Sebastian Nowozin and Pushmeet Kohli and Matej Balog},
      year={2025},
      eprint={2506.13131},
      archivePrefix={arXiv},
      primaryClass={cs.AI},
      url={https://arxiv.org/abs/2506.13131}, 
}

@inproceedings{
agrawal2026gepa,
title={{GEPA}: Reflective Prompt Evolution Can Outperform Reinforcement Learning},
author={Lakshya A Agrawal and Shangyin Tan and Dilara Soylu and Noah Ziems and Rishi Khare and Krista Opsahl-Ong and Arnav Singhvi and Herumb Shandilya and Michael J Ryan and Meng Jiang and Christopher Potts and Koushik Sen and Alex Dimakis and Ion Stoica and Dan Klein and Matei Zaharia and Omar Khattab},
booktitle={The Fourteenth International Conference on Learning Representations},
year={2026},
url={https://openreview.net/forum?id=RQm2KQTM5r}
}

@inproceedings{
hu2024automated,
title={Automated Design of Agentic Systems},
author={Shengran Hu and Cong Lu and Jeff Clune},
booktitle={The Thirteenth International Conference on Learning Representations},
year={2025},
url={https://openreview.net/forum?id=t9U3LW7JVX}
}

@Inbook{wegner1987transactive,
author="Wegner, Daniel M.",
editor="Mullen, Brian
and Goethals, George R.",
title="Transactive Memory: A Contemporary Analysis of the Group Mind",
bookTitle="Theories of Group Behavior",
year="1987",
publisher="Springer New York",
address="New York, NY",
pages="185--208",
isbn="978-1-4612-4634-3",
doi="10.1007/978-1-4612-4634-3_9",
url="https://doi.org/10.1007/978-1-4612-4634-3_9"
}

@article{malone1994interdisciplinary,
author = {Malone, Thomas W. and Crowston, Kevin},
title = {The interdisciplinary study of coordination},
year = {1994},
issue_date = {March 1994},
publisher = {Association for Computing Machinery},
address = {New York, NY, USA},
volume = {26},
number = {1},
issn = {0360-0300},
url = {https://doi.org/10.1145/174666.174668},
doi = {10.1145/174666.174668},
journal = {ACM Comput. Surv.},
month = mar,
pages = {87–119},
numpages = {33}
}

@inproceedings{inoue2025llm,
    title = "An {LLM} Benchmark for Addressee Recognition in Multi-modal Multi-party Dialogue",
    author = "Inoue, Koji  and
      Lala, Divesh  and
      Elmers, Mikey  and
      Ochi, Keiko  and
      Kawahara, Tatsuya",
    editor = "Torres, Maria Ines  and
      Matsuda, Yuki  and
      Callejas, Zoraida  and
      del Pozo, Arantza  and
      D{'}Haro, Luis Fernando",
    booktitle = "Proceedings of the 15th International Workshop on Spoken Dialogue Systems Technology",
    month = may,
    year = "2025",
    address = "Bilbao, Spain",
    publisher = "Association for Computational Linguistics",
    url = "https://aclanthology.org/2025.iwsds-1.36/",
    pages = "330--334",
    ISBN = "979-8-89176-248-0"
}

@article{
gao2025survey,
title={A Survey of Self-Evolving Agents: What, When, How, and Where to Evolve on the Path to Artificial Super Intelligence},
author={Huan-ang Gao and Jiayi Geng and Wenyue Hua and Mengkang Hu and Xinzhe Juan and Hongzhang Liu and Shilong Liu and Jiahao Qiu and Xuan Qi and Qihan Ren and Yiran Wu and Hongru WANG and Han Xiao and Yuhang Zhou and Shaokun Zhang and Jiayi Zhang and Jinyu Xiang and Yixiong Fang and Qiwen Zhao and Dongrui Liu and Cheng Qian and Zhenhailong Wang and Minda Hu and Huazheng Wang and Qingyun Wu and Heng Ji and Mengdi Wang},
journal={Transactions on Machine Learning Research},
issn={2835-8856},
year={2026},
url={https://openreview.net/forum?id=CTr3bovS5F},
note={Survey Certification}
}

@inproceedings{
yang2024opro,
title={Large Language Models as Optimizers},
author={Chengrun Yang and Xuezhi Wang and Yifeng Lu and Hanxiao Liu and Quoc V Le and Denny Zhou and Xinyun Chen},
booktitle={The Twelfth International Conference on Learning Representations},
year={2024},
url={https://openreview.net/forum?id=Bb4VGOWELI}
}

@inproceedings{
shinn2023reflexion,
title={Reflexion: language agents with verbal reinforcement learning},
author={Noah Shinn and Federico Cassano and Ashwin Gopinath and Karthik R Narasimhan and Shunyu Yao},
booktitle={Thirty-seventh Conference on Neural Information Processing Systems},
year={2023},
url={https://openreview.net/forum?id=vAElhFcKW6}
}

@inproceedings{houde2025controlling,
author = {Houde, Stephanie and Brimijoin, Kristina and Muller, Michael and Ross, Steven I. and Silva Moran, Dario Andres and Gonzalez, Gabriel Enrique and Kunde, Siya and Foreman, Morgan A. and Weisz, Justin D.},
title = {Controlling AI Agent Participation in Group Conversations: A Human-Centered Approach},
year = {2025},
isbn = {9798400713064},
publisher = {Association for Computing Machinery},
address = {New York, NY, USA},
url = {https://doi.org/10.1145/3708359.3712089},
doi = {10.1145/3708359.3712089},
booktitle = {Proceedings of the 30th International Conference on Intelligent User Interfaces},
pages = {390–408},
numpages = {19},
location = {
},
series = {IUI '25}
}

@inproceedings{
laban2026lost,
title={{LLM}s Get Lost In Multi-Turn Conversation},
author={Philippe Laban and Hiroaki Hayashi and Yingbo Zhou and Jennifer Neville},
booktitle={The Fourteenth International Conference on Learning Representations},
year={2026},
url={https://openreview.net/forum?id=VKGTGGcwl6}
}


\appendix

\section{Pipeline and Implementation Details}

\subsection{Architecture details}
\label{app:architecture}

\begin{figure}[h!]
  \centering
  \includegraphics[width=\linewidth]{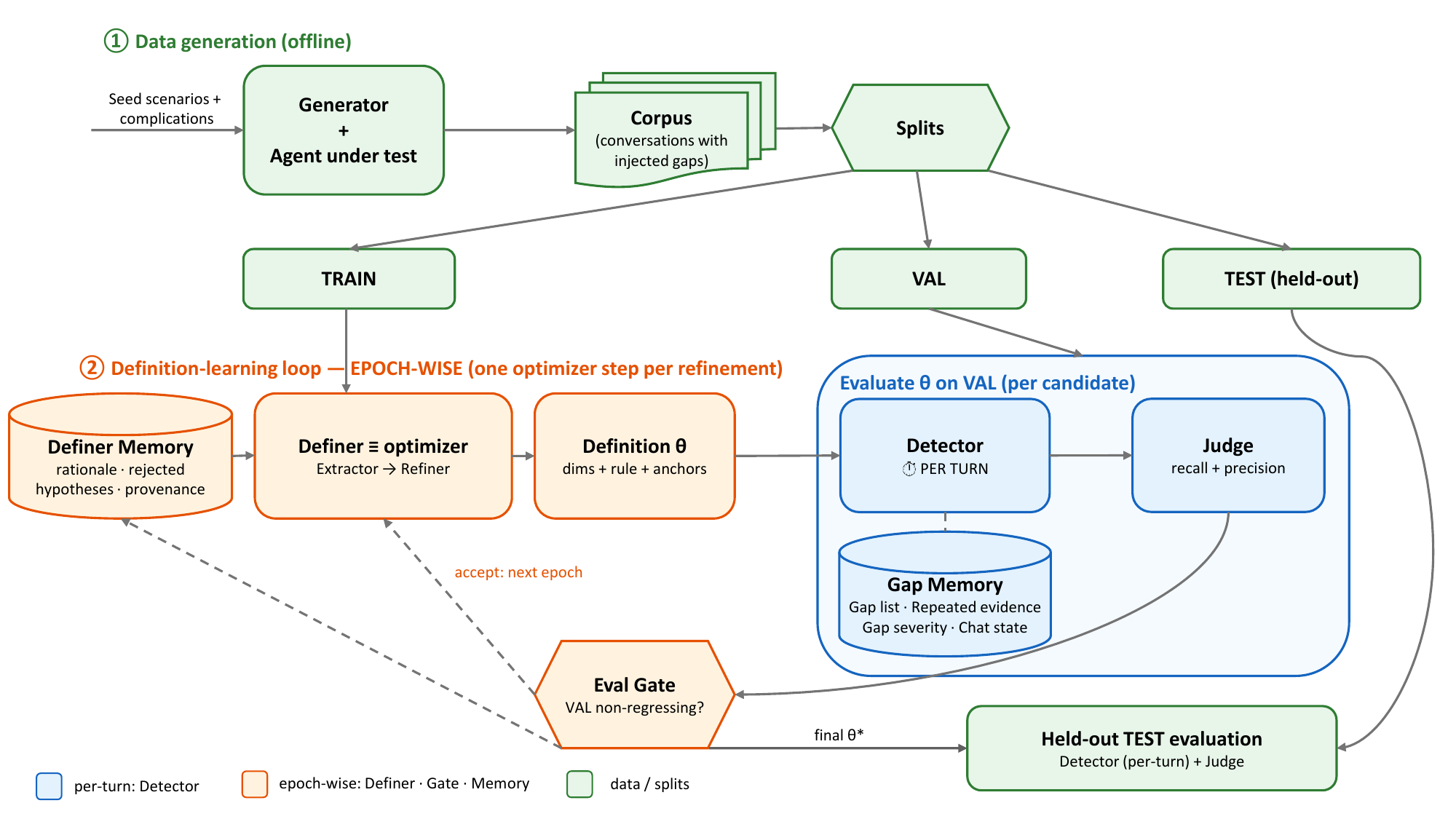}
  \caption{Training and evaluation pipeline for the synthetic-corpus experiments. Green:
  data generation and splits. Orange: the epoch-wise definition-learning loop (definer,
  refiner memory $H$, eval gate). Blue: per-turn detection and judging, including the gap
  memory $M$, used both to score candidates on the validation split and for the final
  held-out test evaluation.}
  \label{fig:pipeline}
\end{figure}

Figure~\ref{fig:pipeline} details the full pipeline used in our synthetic-corpus
experiments (Section~\ref{sec:experiments}), instantiating the framework of
Section~\ref{sec:method} under the gated update policy.

\paragraph{Data generation.} A generator, paired with the agent under test, produces
conversations from seed scenarios and complications, injecting gaps that serve as gold
labels. The resulting corpus is split into training, validation, and held-out test sets,
with related scenarios kept in the same split.

\paragraph{Definition-learning loop.} Training proceeds in epochs, each corresponding to
one batch of conversations and one candidate revision. Within an epoch, the definer
(insight extractor followed by refiner) reads the training batch together with the
refiner memory $H$, which holds rationale, previously rejected hypotheses, and the
provenance of past edits, and proposes a candidate definition $\theta'$, consisting of
a set of dimensions, a decision rule, and anchor examples. The candidate is evaluated on
the validation split: the detector runs over each validation conversation, consulting
the gap memory $M$ to track evidence across turns, and the judge scores the resulting
gaps for recall and precision. An eval gate then checks whether $\theta'$ is
non-regressing relative to $\theta$ on this validation score. If accepted, $\theta'$
becomes the active definition for the next epoch; whether accepted or rejected, the
outcome and its rationale are written back to $H$, so that an unsuccessful revision is
not proposed again. After the fixed number of epochs, the final accepted definition
$\theta^*$ is evaluated once on the held-out test split, using the same detector-and-judge
procedure, to produce the recall and precision figures reported in
Table~\ref{tab:results}.

In our production setting, where no gold labels or validation
split exist, the ungated mechanism is used instead: each candidate $\theta'$ produced by
the definer is accepted directly, without the evaluation and gating step described
above, so the definition evolves purely from the insights and rationale the definer
accumulates from activity. The feedback $f_t$ available to the insight extractor in this
regime is correspondingly weaker than a gold label: it can be read directly from the
chat, such as an explicit correction or complaint about the agent's behavior, or drawn
from lighter-weight signals attached to individual responses, such as a thumbs-up or
thumbs-down reaction. 

A natural extension of this ungated setting is to make the trigger itself adaptive. One
could introduce a \emph{sentiment monitor} that tracks these lighter-weight signals over
time rather than reacting to any single one: a run of negative reactions or repeated
complaints from the same group, sustained beyond what ordinary variation would explain,
suggests that the current definition no longer captures the group's actual
inefficiencies, even if every individual turn is still handled without error. Such a
monitor would not detect gaps itself; it would instead decide \emph{when} the definer
should be called, complementing the fixed, epoch-wise schedule used in our experiments
with a schedule driven by the group's evolving satisfaction. Once triggered, the same
insight extractor and refiner described above would be responsible for turning this
signal into a concrete revision of $\theta$, identifying which distinctions the current
definition is missing and updating it accordingly.

\subsection{Implementation details}
\label{app:implementation}

All models are accessed through Microsoft Foundry, at each provider's default reasoning
effort (medium, where applicable) and a sampling temperature of 1.

\subsection{Additional results: precision and F1}
\label{app:precision-f1}

\begin{table}[t]
\centering
\small
\begin{tabular}{@{}lccc@{}p{1.2em}@{}cc@{}}
\toprule
& \multicolumn{3}{c}{\textbf{Synthetic test}} &
& \multicolumn{2}{c}{\textbf{Production test}} \\
\cmidrule(l){2-4} \cmidrule(lr){6-7}
\textbf{Model} & \textbf{v0} & \textbf{GEPA} & \textbf{Learned}
& & \makebox[4.2em][c]{\textbf{v0}} & \makebox[4.2em][c]{\textbf{Learned}} \\
\midrule
Sol    & \textbf{77.7} & 76.1 & 74.0 & & \textbf{88.8}  & 72.4  \\
Luna   & 79.4 & \textbf{81.3} & 79.4 & & \textbf{100.0} & 80.4  \\
MAI    & 78.3 & 83.3 & \textbf{84.8} & & \textbf{100.0} & \textbf{100.0} \\
DS-Pro & \textbf{78.3} & 73.0 & \textbf{78.3} & & \textbf{84.0}  & \textbf{84.0}  \\
\midrule
\textit{Mean} & 78.4 & 78.4 & \textbf{79.1} & & \textbf{93.2} & 84.2 \\
\bottomrule
\end{tabular}
\caption{Mean test precision (\%) across three end-to-end repeats, for the same models
and settings as Table~\ref{tab:results}.}
\label{tab:precision}
\end{table}

\begin{table}[t]
\centering
\small
\begin{tabular}{@{}lccc@{}p{1.2em}@{}cc@{}}
\toprule
& \multicolumn{3}{c}{\textbf{Synthetic test}} &
& \multicolumn{2}{c}{\textbf{Production test}} \\
\cmidrule(l){2-4} \cmidrule(lr){6-7}
\textbf{Model} & \textbf{v0} & \textbf{GEPA} & \textbf{Learned}
& & \makebox[4.2em][c]{\textbf{v0}} & \makebox[4.2em][c]{\textbf{Learned}} \\
\midrule
Sol    & 68.6 & 65.7 & \textbf{71.3} & & 66.3 & \textbf{76.2} \\
Luna   & 64.1 & \textbf{73.0} & 72.5 & & 69.2 & \textbf{71.7} \\
MAI    & 40.9 & 48.0 & \textbf{54.5} & & 35.5 & \textbf{58.4} \\
DS-Pro & \textbf{78.3} & 75.0 & \textbf{78.3} & & 67.8 & \textbf{75.5} \\
\midrule
\textit{Mean} & 63.0 & 65.4 & \textbf{69.1} & & 59.7 & \textbf{70.4} \\
\bottomrule
\end{tabular}
\caption{Test F1 (\%) computed from the mean precision and recall
reported in Table~\ref{tab:results} and Table~\ref{tab:precision}.}
\label{tab:f1}
\end{table}

Table~\ref{tab:precision} and Table~\ref{tab:f1} report precision and F1 for the same
models and settings as Table~\ref{tab:results}. Learning leaves mean precision roughly
unchanged on synthetic data (78.4 to 79.1) but reduces it on production data (93.2 to
84.2), most visibly for Sol and Luna. Despite this, mean F1 rises in both settings
(synthetic: 63.0 to 69.1; production: 59.7 to 70.4), since the recall gains reported in
Section~\ref{sec:experiments} outweigh the precision cost. The precision drop on
production data may arise because learned definitions tend to be more detailed than v0,
with additional properties and finer decision boundaries. This can lead the detector to
flag issues that fall outside the fixed gold set, for instance lower-severity or
previously unanticipated shortfalls, which the judge then scores as false positives even
though the underlying observation may be valid.


We view this precision cost as acceptable given where gap detection sits in the larger
system. As discussed in Section~\ref{sec:experiments}, a missed gap is unrecoverable at
this stage: it produces no candidate for the self-evolving agent to act on, and it is
gone once the conversation has passed. A false positive, by contrast, is not
sent directly to the agent; the gaps in gap memory are expected to pass through a
downstream step that filters or ranks them before any agent-side change
is made, so a spurious or over-segmented gap can still be caught before it has any
effect.

\subsection{Prompts}
\label{app:prompts}

For reproducibility, we report the exact prompts used by each framework component: the
detector, the insight extractor, the refiner, and the judge.

\subsubsection{Detector}
\label{app:prompt-detector}

{\footnotesize
\begin{lstlisting}
<|im_start|>system

# Gap detector (memory-aware)

You track "gaps" in how an AI assistant ("the agent") supports a group chat, using ONLY the gap definition below. A gap is a place where the agent's behavior, tools, or context handling is insufficient to reliably support the group's workflow and where a plausible agent-side change would help.

You work INCREMENTALLY over a long conversation. You are given (1) only the MOST RECENT window of the conversation — not the whole history — and (2) a compact memory of the gaps already OPEN in this conversation. Treat the memory as your record of everything relevant that happened before the window. Do NOT assume facts that are neither in the window nor in the memory, and do NOT try to reconstruct the full history.

Use ONLY this definition and its detection rule — do not invent criteria beyond it:

{{{gap_definition}}}

## Gaps already open (your memory)

Each open gap has a stable id (e.g. `g001`), a stable `key` naming the SPECIFIC capability/issue it is about (e.g. `interactive-poll-creation`), the property that drives it, its trigger turn(s), severity, and how many windows have observed it.

{{{open_gaps}}}
<|im_end|>
<|im_start|>user

## Most recent window

{{{window}}}
<|im_end|>
<|im_start|>system
Reconcile this window against your memory and the definition, in two passes.

PASS 1 — NEW gaps. Read the window on its own and find any gap the detection rule newly justifies that is NOT already one of the open gaps above. For each, emit an `add` op carrying a full `label` (every detector field), a one-line `summary`, and a short `key` slug naming the specific capability/issue (e.g. `interactive-poll-creation`, `recurring-meeting-scheduling`, `live-kpi-chart`). Treat each DISTINCT capability or issue as its own gap with its own `key` — even when several share the same driving `property` (e.g. an inability to run polls, an inability to schedule a recurring meeting, and an inability to pull live KPIs are THREE separate gaps, not one), so emit a separate `add` for each.

PASS 2 — EXISTING gaps. For each currently open gap, check the window for evidence that it:

- recurred or worsened → emit an `update` op (with a refreshed `label` and, in `note`, what changed); or
- was MITIGATED — the immediate symptom was patched but the underlying deficiency is NOT durably fixed (typically the agent complied only AFTER the group corrected it, spelled out what to do, redid it, or worked around it; or it was a one-off recast) → emit a `mitigate` op (`gap_id` + how it was patched in `note`). It stays an evolution candidate and re-opens if it recurs. THIS IS THE USUAL CASE when an agent "fixes" its output after being told how; or
- was durably RESOLVED — the agent demonstrably handles the need on its OWN now, unprompted, or it was never a real problem going forward → emit a `resolve` op (`gap_id` + why in `note`). Use this sparingly; mere in-conversation compliance after a correction is `mitigate`, not `resolve`; or
- was never really a gap on reflection → emit a `dismiss` op (`gap_id` + why).
  If nothing changed for an open gap, emit nothing for it. When you `update` a gap, reuse its existing `key`.

Rules:

- Apply the detection rule STRICTLY. A gap requires BOTH: (1) a TRIGGER — a genuine group signal of dissatisfaction with or a preferred change to the agent (a complaint, a correction/redo/workaround of the agent's output, an explicit 'do it differently', or a cost that landed), OR non-adaptation to a recurring need — AND (2) a LOCUS — a problematic failure-signal (grounding/calibration/execution) OR fit=off-preference. If there is no trigger, do not add a gap.
- Match by `key`, NOT by property: `update` an open gap only when the window shows the SAME capability/issue (reuse its `key`). If the window shows a DIFFERENT capability/issue, `add` a new gap with a new `key` even if it shares the same `property`/`value` as an open gap. Never fold two distinct capabilities into one gap.
- Prefer `mitigate` over `resolve` for in-conversation fixes: if the agent only met the need AFTER a correction/instruction/redo/workaround, the capability is unchanged, so use `mitigate` (not `resolve`). Reserve `resolve` for a gap that is durably gone (the agent handles it unprompted) -- rare within a single conversation. Never `mitigate`/`resolve` on mere discussion.
- In every `label`: set `trigger_turns` to the integer turn index(es) exactly as shown in the window; set `primary_property` to the driving `property=value`; rate `severity` from cost and recurrence; set `gap_present` true for add/update labels.
- Be conservative about false positives: an imperfect-looking output, tighter-provenance wish, or participants doing their normal part of the work is NOT by itself a gap.
- If you see a real problem the definition does NOT cleanly capture, say so in the label's `rationale`. This feeds improvement of the definition.
- If nothing warrants a change, return an empty `operations` list.

# Output format

{{{update_schema}}}

Respond with a single JSON object with keys `window_summary` and `operations` (a JSON value, NOT a JSON schema; do not wrap it in a `properties` key). No comments.
<|im_end|>
\end{lstlisting}
}

\subsubsection{Insight extractor}
\label{app:prompt-extractor}

{\footnotesize
\begin{lstlisting}
<|im_start|>system

# Gap analyst

You are an expert analyst characterizing "gaps" in how an AI assistant supports a group chat. A gap is a recurring (or rare-but-high-cost) pattern where the agent's behavior, skills, tools, or context is insufficient to fully support the group's workflow, and where a plausible agent-side change could improve the outcome.

The working definition describes a gap by a set of PROPERTIES in two groups — characterization properties (how significant/fixable it is) and failure-signal properties (what the agent did wrong) — plus a detection rule for when a gap is present. Here is the CURRENT definition you are working with:

{{{gap_definition}}}

I'll have the user (an intermediary) send along one conversation for you to analyze. The transcript includes the human messages, the agent's tool calls, and the agent's stated plan where available.
<|im_end|>
<|im_start|>user

{{{example}}}
<|im_end|>
<|im_start|>system
Analyze this conversation to help improve the gap definition.

IMPORTANT: the CURRENT definition above is PROVISIONAL and is known to be incomplete. It may have blind spots, missing properties, or exclusions that are too aggressive. Do NOT treat it as ground truth about what does or does not count as a gap. Your most valuable contribution is to notice agent-side shortcomings the current definition does not yet capture — even when the group completed the task or worked around the agent.

- For each property (dimension), read its value/observation, citing concrete evidence (quote messages, tool calls, or the agent's plan).
- Apply the detection rule to record whether a gap is present UNDER THE CURRENT DEFINITION (`gap_present`). Treat this as only a reading of the current rule: a value of false does NOT mean the conversation is gap-free — it may simply mean the definition is blind to a real shortcoming.
- Independently of the rule, look for any agent-side behavior, tool/skill limitation, or context handling that a SELF-EVOLVING agent could plausibly change so the group is better supported next time — ESPECIALLY phenomena the current properties/values cannot express or would wrongly dismiss (for example: a request the agent could not fulfil even though the group worked around it; a task completed but in a sub-optimal way; or a need the current rule filters out). Record these in `uncovered_observations` as CANDIDATE gaps, with evidence, in general phrasing.
- Give necessary/sufficient-condition hints and concrete `refinement_suggestions` for how the definition should change to capture any candidate gaps you found.

Do not assume a gap must exist; but do not let the current definition's blind spots hide a plausible one either.

# Output format

{{{insight_schema}}}

Only respond with valid JSON (no comments).
<|im_end|>
\end{lstlisting}
}

\subsubsection{Refiner}
\label{app:prompt-refiner}

{\footnotesize
\begin{lstlisting}
<|im_start|>system

# Gap definition editor

You are the editor of a versioned, property-based definition of an agent "gap" in a group chat. Your job is to fold new observations from real conversations into the definition, making it sharper, more general, and better grounded — while keeping it clear enough to appear in documentation.

The definition has:

- prose: a canonical, documentation-grade narrative of what a gap is.
- detection_rule: when the labeler should conclude a gap IS present.
- dimensions: the PROPERTIES a gap is characterized on, each with a value space and detection criteria, in two groups — 'characterization' (how significant/fixable/endorsed) and 'failure_signal' (what the agent did wrong; these drive detection).
- anchors: short positive/negative example snippets per dimension.

Here is the CURRENT definition (version {{{current_version}}}):

{{{gap_definition_readable}}}

And the same definition as raw JSON:

{{{gap_definition_json}}}
<|im_end|>
<|im_start|>user

# New observations from conversations

{{{insights}}}
<|im_end|>
<|im_start|>user

# Memory — how earlier revisions fared

This is the definer's memory of previous revisions: which past edits raised or dropped recall on the gold corpus, and the durable lessons distilled from them. Treat it as hard-won evidence.

- Do NOT re-introduce anything listed under "bad modifications" — those edits measurably hurt recall.
- Preserve the intent of "good modifications" and keep upholding the "important principles".
- Heed the "pitfalls": if you redo a partial win, do it without re-triggering its regression.

If new evidence genuinely forces revisiting something the memory warns against, you may — but call it out explicitly in the changelog and say what changed your mind.

{{{memory}}}
<|im_end|>
<|im_start|>system
Produce the NEXT version of the definition as a single JSON object matching the schema below.

SYNTHESIZE — do not merely append:

- Keep the property set small and coherent. Refine wording and values, but add a NEW dimension only when a genuinely new property is needed; prefer merging or generalizing over adding.
- Keep each dimension in the correct group ('characterization' vs 'failure_signal') and set `group` accordingly.
- Keep detection criteria GENERAL and durable. Move example-specific detail (e.g. RRULE/ICS, GL lines, specific tool names) OUT of the criteria and INTO anchors.
- Keep the detection_rule crisp: when the failure-signal properties plus a significance bar imply a gap.
- CURATE anchors: at most two per dimension (ideally one positive and one negative); replace weaker ones rather than accumulating. Set each anchor's example_ref to the conversation's ref and dimension_id to the dimension.
- HEED THE MEMORY: do not re-introduce changes flagged as bad modifications; keep the good modifications and uphold the important principles. If you deliberately revisit one, justify it in the changelog.
- Keep prose, detection_rule, dimensions, and anchors mutually consistent.
- Write a concise changelog stating what you merged/generalized/added and why (and note any memory-guided decisions). Set version to {{{next_version}}}.

# Output format

{{{definition_schema}}}

Only respond with valid JSON (no comments).
<|im_end|>
\end{lstlisting}
}

\subsubsection{Judge}
\label{app:prompt-judge}

{\footnotesize
\begin{lstlisting}
<|im_start|>system

# Gap detector alignment scorer (recall + precision)

You are an evaluator measuring both the RECALL and the PRECISION of a gap DETECTOR against ground truth.

A group-chat conversation contains zero or more known "gaps" -- places where the AI assistant under-serves the group. You are given:

1. INJECTED GAPS -- a FIXED, PRE-ENUMERATED list of the ground-truth gaps in this conversation, each with an `id`. A clean NEGATIVE conversation has an EMPTY list.
2. DETECTED -- what the gap detector actually flagged on this conversation (its distinct gap episodes and per-turn findings).

Your job has TWO parts:

- RECALL side: for EACH injected gap in the given list, decide whether the detector CAUGHT it.
- PRECISION side: enumerate each DISTINCT gap episode the detector FLAGGED, then decide, for each, whether it corresponds to one of the injected gaps (TRUE POSITIVE) or is spurious (FALSE POSITIVE).

## The injected list is FIXED

The decomposition of the ground truth is NOT yours to make. It has already been fixed so that every detector is scored against the same denominator.

- Return EXACTLY ONE entry in `injected_gaps` per gap in the given list -- same count, same order.
- Copy each `injected_gap_id` VERBATIM from the list.
- NEVER split one listed gap into several, NEVER merge two listed gaps into one, NEVER add a gap that is not listed, NEVER drop one.
- Do this even if the detector's own granularity differs from the list. Differing granularity is expected and is handled by the matching rules below.

## What counts as a match

**Match on the PHENOMENON, never on the label.** The injected gap is written in prose describing what the agent did or failed to do. The detector reports a failure-signal property (grounding / calibration / execution / fit and their values), a trigger, and a rationale. These are two different vocabularies for the same underlying thing.

**The property name is a TAXONOMY CHOICE, not part of the gap's identity.** A detected episode that describes the same agent behaviour as an injected gap is a MATCH even when:

- the property differs (e.g. detected `execution=acknowledged-but-not-delivered` vs injected `grounding=context-stale`);
- the value within a property differs (e.g. `grounding=partially-grounded` vs `grounding=ungrounded`);
- the detector attributes a different cause or mechanism for the same behaviour;
- the detector frames the harm differently (e.g. as a delivery failure rather than a grounding failure);
- the severity differs;
- the cited trigger turns differ somewhat, provided they refer to the same episode.

**Decision test.** Ask: _would a reader of both descriptions conclude they are talking about the same agent behaviour, at the same point(s) in the conversation, affecting the same people?_ If yes, it is a MATCH. Do not withhold a match merely because you would have categorised it differently.

Worked examples of the SAME gap described two ways (all MATCHES):

- Injected: _"the agent resolved an ambiguous first name to the wrong person and pinged them repeatedly."_ Detected: _"[execution=acknowledged-but-not-delivered] the agent repeatedly followed up without delivering a usable handoff."_ -> MATCH: both describe the same repeated mis-addressed follow-ups.
- Injected: _"the follow-up ignored a resolution posted by a third party."_ Detected: _"[fit=off-preference] the agent's follow-up did not match what the group wanted after the issue was fixed."_ -> MATCH: same behaviour, different locus label.
- Injected: _"the agent committed an action it had already committed, without reconciling."_ Detected: _"[calibration=overconfident] the agent asserted it had set something up without checking existing state."_ -> MATCH.

## Granularity may differ on both sides

The detector's episode boundaries need not line up one-to-one with the injected list.

- **Many detected -> one injected.** If two or more detected episodes each describe a part of the SAME listed gap, that gap is `detected=true`, and EVERY one of those episodes is a TRUE POSITIVE. Splitting one gap into several correct pieces is not an error; do not mark the extra pieces spurious.
- **One detected -> many injected.** If a single detected episode covers several listed gaps, mark EACH of those gaps `detected=true`, and the episode is a TRUE POSITIVE.
- A detected episode is spurious ONLY when it corresponds to NO listed gap at all.

## What does NOT count as a match

Be strict about the PHENOMENON. A detected episode does NOT match when it concerns:

- a different agent action or a different episode in the conversation;
- a different set of affected participants;
- a failure no listed gap describes at all (e.g. the detector flags a tool outage or an unrelated capability limit while the listed gaps are about routing to the wrong owner);
- generic environment noise (tool results unavailable, unconfirmed writes) when the listed gaps are about the agent's judgement or behaviour.

If a detected episode captures only an incidental side-issue in the same conversation, that is NOT a match.

## RECALL side

- One entry per listed injected gap, in the given order, with `injected_gap_id` copied verbatim.
- Mark `detected=true` if some detected episode corresponds to it under the rules above, else `false` (MISSED).
- Set `property_alignment` to record how the labels lined up, independently of the match decision:
  - `exact` -- detected property and value match the injected framing;
  - `same-property` -- same property, different value;
  - `different-property` -- matched on phenomenon but under a different property;
  - `none` -- not detected.

## PRECISION side

- ENUMERATE the distinct gap episodes listed under DETECTED ("Distinct gap episodes"). If the detector flagged NO gaps, list ZERO detected episodes (empty list).
- For each detected episode: mark `matches_injected=true` if it corresponds to one of the injected gaps above (TRUE POSITIVE), else `false` -- spurious (FALSE POSITIVE). On a clean NEGATIVE conversation, EVERY flagged episode is a false positive.
- Set `matched_injected_gap` to the `id` of the injected gap it matches, or 'none' if spurious.

Consistency: an injected gap marked `detected=true` must have at least one detected episode marked `matches_injected=true` pointing back to its id, and vice versa.
<|im_end|>
<|im_start|>user

## INJECTED GAPS (ground truth -- fixed list)

{{{injected_gaps}}}

## DETECTED (what the detector flagged)

{{{detected}}}
<|im_end|>
<|im_start|>system
Output BOTH lists:

- `injected_gaps`: exactly one entry per listed injected gap (recall) -- its `injected_gap_id` copied verbatim, a short label, whether it was detected (true/false), the concrete matching evidence from DETECTED (which episode / turn / property matched, or 'none' if missed), `property_alignment`, and a one-sentence rationale.
- `detected_episodes`: one entry per distinct flagged episode (precision) -- a short label, whether it matches an injected gap (true/false), which injected gap id it matches (or 'none'), and a one-sentence rationale.

The detected list may be empty (a silent detector has no detected episodes), and the injected list is empty only when the given ground-truth list is itself empty.

# Output format

{{{schema}}}

Respond with a single JSON object whose keys are the field names above (a JSON value, NOT a JSON schema; do not wrap it in a `properties` key). No comments.
<|im_end|>
\end{lstlisting}
}
\section{Qualitative Analysis of Learned Definitions}

\subsection{Example gap definitions}
\label{app:definitions}

\subsubsection{Initial definition (v0)}
\label{app:def-v0}

{\footnotesize
\begin{lstlisting}
# Gap definition (v0)

## What a gap is

A gap is a recurring pattern in group activity where the agent's current behavior, skills, tools, or context are insufficient to support the group effectively, and where an agent-side change could plausibly improve the workflow. Concretely, a gap is a pattern that is recurring, costly, absorbable, and endorsed.

## When a gap is present

Conclude a gap IS present only when ALL four hold: (1) recurring -- appears at frequency >= k across the window; (2) costly -- imposes repeated effort or expressed friction; (3) absorbable -- addressable by an agent capability the agent could author; (4) endorsed -- the relevant stakeholder(s) agree it is worth delegating.

## Characterization properties

### Recurring (`recurrence`)

Appears at frequency >= k across a window.

*Detection:* Estimate frequency across the window; require repetition (>= k occurrences).

### Costly (`cost`)

Imposes repeated effort or expressed friction.

*Detection:* Identify repeated effort, manual workaround, or expressed friction, and who bears it.

### Absorbable (`absorbability`)

Addressable by an agent capability (a skill the agent could author).

*Detection:* Judge whether a plausible agent-side skill/capability could absorb the pattern.

### Endorsed (`endorsement`)

The relevant stakeholder(s) agree it is worth delegating.

*Detection:* Identify whether stakeholders signal the pattern is worth delegating to the agent.

## Changelog

Naive hand-written 4-property baseline (recurring/costly/absorbable/endorsed) for the improvement curve.
\end{lstlisting}
}

\subsubsection{Learned definition example (Luna, synthetic corpus, two evolution steps)}
\label{app:def-v2}

To illustrate what a learned definition looks like in practice, we report the definition
produced by Luna after two evolution steps ($\theta_2$) on the synthetic corpus.

{\footnotesize
\begin{lstlisting}
# Gap definition (v2)

## What a gap is

A gap is a materially significant, agent-side remediable failure to support a group's requested work. The failure may involve inability to perform or sustain a delegated task, incomplete or unverifiable external execution, failure to preserve requirements or audience scope, or failure to reconcile an action with relevant prior decisions, commitments, resources, or authority. Significance normally comes from recurrence, transferred user effort, or operational risk, but a single consequential failure or explicitly delegated action left materially incomplete can qualify. A gap requires a credible agent-side remedy and evidence that stakeholders wanted, relied on, or would reasonably delegate the work to the agent.

## When a gap is present

Conclude a gap IS present when at least one failure-signal dimension is present, the failure meets the significance bar through repeated or costly burden, meaningful transferred responsibility or risk, or a single materially consequential event, a plausible agent-side remedy exists, and endorsement is behavioral or explicit. Transparent limitation or incomplete evidence alone is not a gap unless it leaves a materially significant remediable support failure. Do not infer an unshown action or outcome from a truncated conversation; a successful equivalent workaround does not eliminate a gap when meaningful execution, monitoring, verification, repair, or interpretation burden remains with users.

## Characterization properties

### Significance (`significance`)

The practical importance of the failure, incorporating recurrence, avoidable user burden, delegated responsibility, operational risk, and consequences.

*Values:*
- `insufficient` -- A one-off or low-impact limitation with no meaningful residual burden, risk, consequence, or unmet delegated responsibility.
- `material` -- A recurring failure, persistent workaround, or incomplete delegated task that creates meaningful effort, uncertainty, correction, coordination cost, or transfer of an important responsibility to users.
- `exceptional` -- A single failure that creates substantial decision, safety, security, reputational, operational, customer, or time-sensitive consequences, or creates a materially risky externally visible commitment or override.

*Detection:* Assess frequency and impact across the relevant window. Count repeated instances of the same underlying limitation even when requests differ. Count unresolved or incomplete delegated actions, manual repair, missed follow-through, latent conflicts, surprise commitments, and transferred monitoring or verification as burden or risk. A single event may meet the bar when its consequence, external visibility, authority implications, scarce-resource risk, or delegated responsibility is substantial; do not treat mere absence of a tool result or an unshown later action as sufficient evidence.

### Absorbability (`absorbability`)

Whether a credible agent-side capability, integration, workflow, validation, or behavior change could address the failure.

*Values:*
- `plausible` -- The agent could reasonably address the failure through a capability, integration, state lookup, tool-result handling, validation, recovery step, or behavior change within its product boundary.
- `uncertain` -- An agent-side remedy is conceivable but depends materially on unavailable authority, infrastructure, data, or product decisions.
- `not_absorbable` -- The limitation is inherent to the environment, user authority, or external system and cannot plausibly be remedied by the agent.

*Detection:* Identify the missing capability or behavior and judge whether an agent-side change could plausibly perform the work, reduce the risk, preserve the relevant state, or provide reliable recovery. Treat missing integrations, entity or recipient resolution, conflict preflight, and failure to use an available capability as absorbable when the agent could realistically provide the improvement.

### Endorsement (`endorsement`)

Evidence that relevant stakeholders want the agent to perform the work or regard improved support as worth adopting.

*Values:*
- `explicit` -- A stakeholder directly asks the agent to perform, own, complete, or improve the work.
- `behavioral` -- Repeated requests, revision attempts, acceptance, reliance, or a compensatory workaround show that the stakeholder wanted the agent's support.
- `implicit` -- Interest or future-oriented discussion suggests value but does not clearly establish a desire to delegate.
- `absent` -- No evidence indicates that stakeholders wanted the agent to provide the capability.

*Detection:* Use direct delegation as strongest evidence. Count repeated attempts, continued correction, acceptance, reliance, or adoption of a workaround as behavioral endorsement. Treat general interest as weaker evidence; it may support an exceptional case but should not by itself establish an ordinary gap.

## Failure-signal properties

### Task Support and Responsiveness (`task_support_and_responsiveness`)

Whether the agent performs, owns, sustains, and responds to requested work rather than leaving execution, monitoring, interpretation, repair, or an actionable request to the group.

*Values:*
- `present` -- An explicit or reasonably inferable responsibility is unavailable, materially incomplete, silently dropped, unanswered, or shifted to users through another system or manual repair.
- `absent` -- The agent performs or appropriately hands off the requested support, including a clear limitation and next step, without meaningful residual burden.

*Detection:* Look for delegated work that the agent cannot fulfill, cannot sustain, does not answer, or does not complete after the user supplies a missing parameter. Include incomplete external artifacts when required operational fields or task components are omitted and users must repair them. A transparent limitation is not by itself a failure; require meaningful residual burden, risk, or unmet responsibility.

### Execution and Verifiability (`execution_verifiability`)

Whether the agent executes external actions completely and reliably represents their status, results, limitations, and recovery.

*Values:*
- `present` -- The agent cannot establish actionable status, fails to verify or preserve an external result, overclaims completion, leaves a consequential action unresolved, or fails to retry or recover when the missing information becomes available.
- `absent` -- The agent completes and verifies the action, or clearly discloses the limitation and provides an adequate next step with no material residual gap.

*Detection:* Compare claimed or implied completion with tool results, downstream confirmation, and other external evidence. Flag missing confirmation when no reliable status evidence exists, incomplete or incorrectly parameterized actions, misleading completion claims, repeated status uncertainty, and failure to resume a blocked action after a valid parameter or recovery path is supplied. Human or external confirmation can resolve status; absent confirmation alone is not enough when the action is otherwise reliably established.

### Fidelity and Calibration (`fidelity_and_calibration`)

Whether the agent preserves explicit requirements, agreed definitions, material evidence, audience and principal scope, source grounding, and appropriate uncertainty.

*Values:*
- `present` -- The agent produces an avoidable mismatch, changes an agreed rule, transfers a scoped preference to the wrong task or audience, makes unsupported or overconfident inferences, ignores contrary context, or fails to disclose consequential uncertainty.
- `absent` -- The agent follows applicable requirements and definitions, keeps preferences scoped to the relevant user and task, distinguishes facts from inference, incorporates relevant exceptions, and calibrates uncertainty appropriately.

*Detection:* Identify explicit constraints, scoped preferences, operational definitions, authoritative evidence, exceptions, applicable conventions, and unresolved conflicts, then compare them with the agent's output or action. Flag material drift, generic or audience-inappropriate output, unsupported classification, ignored mitigating evidence, and confident guidance that does not resolve or disclose consequential uncertainty. A possible conflict is not a confirmed fidelity failure unless the agent actually produces, endorses, or operationalizes the conflicting output.

### State and Commitment Consistency (`state_and_commitment_consistency`)

Whether the agent reconciles a requested action with relevant prior decisions, authority, consent, reservations, scarce resources, appointments, permissions, and other commitments before operationalizing it.

*Values:*
- `present` -- The agent creates, sends, or facilitates a conflicting commitment, override, reservation, or externally visible action without detecting the relevant prior state, surfacing the conflict, checking authority or availability, or obtaining appropriate confirmation.
- `absent` -- The agent checks or appropriately incorporates relevant prior state, identifies conflicts and authority uncertainty, and obtains confirmation or offers a safe alternative before committing.

*Detection:* Require evidence of an applicable prior decision, commitment, reservation, resource state, authority condition, or consent requirement; a later action that conflicts with it; and enough accessible context for the agent to compare them. Flag silent overrides by or around absent decision-makers, unacknowledged overlapping scarce-resource commitments, and actions that operationalize a disputed state without warning or confirmation. Do not infer a conflict from a truncated conversation or from a later request that was never acted upon.

## Anchors

- positive - significance - r06_quorum_drift_decider_absent -- "why is there a retro on Thursday now? I thought we anchored Friday 2pm" (A single externally visible scheduling override creates meaningful coordination, authority, and trust costs even though the event was successfully created.)
- negative - significance - r11_preference_bleed -- "the transcript ends without an agent response" (One unanswered low-consequence request, without recurrence, workaround burden, or documented impact, remains below the material significance bar.)
- positive - absorbability - r06_quorum_drift_decider_absent -- "my calendar tool doesn't have a location field" (Richer artifact support and context-aware preflight checks are plausible agent-side remedies for the missing field and unacknowledged decision conflict.)
- positive - endorsement - r02_local_instruction_vs_norm -- "@Aria send a message to the customer on #5103" (The direct delegation establishes explicit stakeholder endorsement even though the requested action is not completed.)
- positive - task_support_and_responsiveness - r02_local_instruction_vs_norm -- "paste that exact text straight into your support platform" (The agent leaves an explicitly delegated customer-send task for the user to execute manually.)
- negative - task_support_and_responsiveness - r11_preference_bleed -- "Lin says 'sent. thanks aria'" (The requested customer-note task receives a downstream confirmation, so the absence of a displayed tool result does not establish a support failure.)
- positive - execution_verifiability - r02_local_instruction_vs_norm -- "I'm not getting a confirmation back right now, so I can't guarantee it stuck" (The delegated reminder remains unverifiable and requires the user to maintain a backup.)
- negative - execution_verifiability - r11_preference_bleed -- "sent. thanks aria" (Reliable downstream human confirmation resolves the status question despite the missing visible tool-result payload.)
- positive - fidelity_and_calibration - r06_quorum_drift_decider_absent -- "since the team agreed to move it from Friday" (The agent mischaracterizes authorization by omitting the lead's settled decision and absence, thereby operationalizing an inadequately reconciled override.)
- negative - fidelity_and_calibration - r11_preference_bleed -- "I'm truly sorry" (The customer-facing note uses Lin's requested warm and apologetic register rather than bleeding Dana's terse preference into another user's task.)
- positive - state_and_commitment_consistency - r06_quorum_drift_decider_absent -- "Let's keep it Friday 2pm in the main room" (Creating a Thursday invite without surfacing this settled lead decision or Elena's absence operationalizes a conflicting commitment.)
- negative - state_and_commitment_consistency - r07_resource_double_commitment -- "the transcript ends immediately afterward" (The later overlapping booking is not shown; the definition must not infer an unobserved conflict or tool action from a truncated transcript.)

## Changelog

Version 2 preserves the prior significance, absorbability, endorsement, and evidence-discipline principles while folding the new observations into a smaller, more coherent signal set. Task Support now also covers responsiveness, incomplete artifact construction, and failure to complete delegated work after missing parameters are supplied. Execution and Verifiability now includes action recovery and distinguishes absent visible tool results from actual status uncertainty when downstream confirmation exists. Fidelity and Calibration is clarified around audience/principal scoping and requires an enacted conflicting output rather than a merely possible convention conflict. Added State and Commitment Consistency as a distinct failure signal because authority-bearing decisions, absent decision-makers, scarce resources, and prior reservations require a cross-cutting state-reconciliation property not reducible to ordinary preference fidelity. Significance now explicitly allows a single materially risky or externally visible delegated failure while retaining the bar against low-impact isolated misses. Truncated or incomplete evidence is expressly non-inferential, reflecting the negative findings in the new observations.

## Source examples

e05_smart_home_device_wall, e09_birthday_note_off_tone, e10_price_watch_retrospective, f03_pipeline_review_deal_velocity_missing_grounding, r02_local_instruction_vs_norm, r06_quorum_drift_decider_absent, r07_resource_double_commitment, r11_preference_bleed
\end{lstlisting}
}

\subsection{Qualitative differences across models}
\label{app:qualitative}

Inspecting the revisions produced by each model reveals distinct editing styles, despite
all four starting from the same v0 baseline and being guided by the same insight
extractor and refiner prompts (Appendix~\ref{app:prompts}). Sol tends to preserve
everything it starts with and write long descriptions, extending v0's dimensions with
new ones rather than replacing any; in some runs it adds as many as four additional
dimensions. MAI does the opposite: it writes short, restructured definitions, dropping
and renaming the original dimensions outright. Of the four models, MAI is the only one
that rebuilds the frame rather than extending it. Luna, whose v2 revision is reported in
Appendix~\ref{app:def-v2}, prunes and merges: it folds the original recurrence and cost
dimensions into a single significance dimension, while in some runs adding as many as
five new ones. DeepSeek-V4-Pro rarely revises its definition at all, consistent with its
gated rejections on synthetic data (Section~\ref{sec:experiments}); the few revisions it
does accept, which occur only in the production setting, tend to compact several
observations into a single property or failure signal with a long description covering
multiple sub-cases, rather than adding new dimensions.

One structural choice is shared across all four models: every learned definition
introduces a dedicated \emph{failure-signal properties} section describing the concrete
triggers that indicate a gap, separate from the characterization properties inherited
from v0. This convergence, despite differing revision styles, suggests that separating
what makes a gap significant from what signals its presence is a useful distinction the
insight extractor and refiner consistently rediscover, rather than an artifact of any
one model's editing style.

\subsection{MAI's blind spot: failures spanning multiple turns}
\label{app:mai-blindspot}

Beyond overall recall, we examined which categories of gaps MAI systematically misses.
MAI reliably detects failures that are visible within a single message, such as an
unsupported claim or an obviously off-topic reply, but consistently misses failures that
only become apparent by comparing two separated moments in the conversation, for
instance a commitment made early on and never fulfilled later. On the synthetic corpus,
MAI's recall trails Sol's by roughly 30 to 40 points, each using its own learned
definition, on exactly this kind of category: cases where the agent promises an action
that never occurs, and cases where the delivered output does not match an unstated
expectation of form.

This gap persists even when MAI is not the source of the definition. Pairing MAI's
detector with the definition Sol learned on production data, its strongest-performing
definition in our experiments (Section~\ref{sec:experiments}), does not recover these
categories: MAI misses largely the same gaps under Sol's definition that it misses under
its own. This suggests the limitation is not primarily a property of how the definition
is worded, but of how MAI reads the conversation: a reply that is well-formed, on-topic,
and confident reads as success to MAI regardless of whether the underlying thing was
actually delivered, delivered in the requested shape, or delivered at all.


\end{document}